\documentclass[11pt]{article}

\usepackage[T1]{fontenc}
\usepackage[margin=1in]{geometry}
\usepackage{microtype}

\usepackage{amsmath,amssymb,amsthm,mathtools}
\usepackage{bm}

\usepackage{graphicx, color}
\usepackage{booktabs}
\usepackage{enumitem}
\usepackage[rgb,dvipsnames]{xcolor}

\usepackage[numbers,sort&compress]{natbib}
\usepackage[colorlinks=true,allcolors=blue]{hyperref}
\usepackage[nameinlink]{cleveref}

\theoremstyle{plain}
\newtheorem{theorem}{Theorem}[section]
\newtheorem{lemma}[theorem]{Lemma}
\newtheorem{proposition}[theorem]{Proposition}
\newtheorem{corollary}[theorem]{Corollary}

\theoremstyle{definition}
\newtheorem{definition}[theorem]{Definition}

\newtheorem{remark}[theorem]{Remark}

\newcommand{\R}{\mathbb{R}}

\newcommand{\rank}{\operatorname{rank}}

\newcommand{\norm}[1]{\left\lVert #1 \right\rVert}

\title{Lower Bounds on Layerwise Calibration Error in Post-Training Neural-Network Weight Quantization}
\author{
    Rayan Saab\textsuperscript{1}\thanks{
        The authors are listed in alphabetical order
        and contributed equally to this work.
    }
    \qquad
    Haoyu Zhang\textsuperscript{2}\footnotemark[1]
    \qquad
    Shihao Zhang\textsuperscript{2}\footnotemark[1]
    \\[0.8em]
    \small\textsuperscript{1}Department of Mathematics and HDSI, UC San Diego, La Jolla, USA
    \\[0.2em]
    \small\textsuperscript{2}Department of Mathematics, UC San Diego, La Jolla, USA
    \\[0.4em]
    \small\texttt{rsaab@ucsd.edu},
    \small\texttt{haz053@ucsd.edu},
    \small\texttt{shz051@ucsd.edu}
}

\begin{document}

\maketitle

\begin{abstract}
Post-training quantization (PTQ) reduces the memory and computational costs of pretrained neural networks by representing their weights at low precision. Numerous PTQ methods have been developed, often involving auxiliary variables, or additional parameters, determining quantization scales with various structures, as well as low-rank corrections. These auxiliary variables induce approximation classes of functions from which a PTQ algorithm selects. While theoretical analyses have established upper bounds on the calibration error for some of the associated PTQ methods, the optimality of such guarantees cannot be quantified without accompanying lower bounds. Indeed, without lower bounds, it is also difficult to compare the approximation power associated with different approximation classes. Thus, having such lower bounds would help design engineers assess the tradeoffs associated with including auxiliary variables.  In this paper, we consider group scaling with per-channel scaling as a special case, low-rank scaling, additive low-rank corrections, and combinations of different scaling choices with additive correction.
Our lower bounds make explicit the dependence on quantization bit-width, the number and structure of the additional parameters, and the geometry of the calibration data. 
\end{abstract}

\section{Introduction}

Large language models (LLMs) are widely used in a range of applications, but their deployment requires substantial storage, data communication, and computational costs. Quantization reduces the number of bits used to represent and multiply matrices, thus lowering these resource requirements. Among numerous quantization approaches developed for this purpose, post-training quantization (PTQ) methods rely on a pre-trained model and a small calibration dataset \cite{frantar2022gptq, lin2024awq, shao2024omniquant, zhang2026beacon} to inform the quantization decision, usually via approximately minimizing layerwise, blockwise or end-to-end error. These methods typically replace floating-point weights (and sometimes also activations) by elements of finite sets, which are often small subsets of a scaled integer grid. 

PTQ methods often use additional ``high-precision'' scaling and correction parameters that accompany the quantization output. A scaling parameter may be shared across an entire weight matrix,
an individual channel (i.e., a row or column), or a smaller group of weights within a channel.
For example, group quantization allows each group of weights to use
a grid with its own scale, adapting the quantization range to
the weights within that group \cite{yao2022zeroquant, frantar2022gptq, shao2024omniquant, liu2025spinquant}. Additional parameters can be introduced through additive low-rank corrections, as in LoftQ, QERA and GPTQ-intrinsic LoRA
\cite{li2024loftq, zhang2025qera, zhang2026gptq}, or through structured
multiplicative scales, as in OneBit, DBF and LoRDS
\cite{xu2024onebit, bovza2025addition, tang2026breaking}.
These auxiliary parameters lead to different classes of quantized weight representations. This raises a natural question: 
\begin{quote}
\itshape
How do the number and
structure of the scaling and correction parameters affect
the approximation power of the resulting representations in weight-only quantization?
\end{quote}
We study this question through the layerwise calibration
error, which measures the change in a layer's output on a fixed calibration data matrix. For each target weight matrix, we consider the infimum of the calibration error over all admissible choices of the parameters within a given representation class. Lower bounds on the worst-case infimal error (that need not be attainable) can therefore identify approximation limitations that apply to every algorithm whose output belongs to the given representation class.
Our goal is to quantify these limitations not only in terms of
quantization precision (i.e., bit-width for the weight matrix), but also in terms of the number and structure of the
auxiliary parameters, and the geometry (e.g., spectrum) of the calibration data. By making these dependencies  explicit, our bounds provide a common basis for comparing different quantization-based representation classes. We discuss these insights
and their implications for quantization in more detail in Section~\ref{subsec:interpretation-bounds}.

\subsection{Related Work}

Many PTQ methods quantize linear layers sequentially, sampling calibration data to guide the choice of quantized weights and other parameters including quantization scales and additional rescaling factors \cite{lybrand2021greedy,frantar2022gptq,lin2024awq,chee2023quip}.  The layerwise calibration error, defined 
in~\eqref{eq:layerwise-calibration-error} below, is widely used
to measure how these choices affect a layer's quantization quality.

Existing works have provided upper bounds on the errors
achieved by specific PTQ algorithms under various assumptions. For example, such guarantees have been established for greedy path-following quantization \cite{lybrand2021greedy,zhang2023provable,zhang2026spfq,ZHANG2025101778}, as well as for GPTQ and Qronos \cite{chee2023quip,zhang2025provable, lifar2026watersic}. These analyses consider simplified settings for the quantization parameters where the quantization scale for a uniform integer grid is often not optimized or selected on a fine granularity. Meanwhile, we analyze how the infimum of the calibration error, regardless of the algorithm applied, changes under more general quantization settings such as those with groupwise scaling or low-rank corrections. Indeed, lower bounds can identify structural approximation limitations even when the representation parameters can be chosen optimally. 

In this direction, \cite{ordentlich2026high, lifar2026watersic} derives rate-distortion lower bounds for quantization with entropy encoding under a Gaussian weight model and develops WaterSIC, which can approach these bounds within a constant rate gap in the high-rate regime. \cite{zhang2026gptq} derives lower bounds for the more practical integer-grid scalar quantization setting with norm-bounded low-rank adaptation. The proposed algorithm, GPTQ-intrinsic LoRA, comes with upper bounds that under its stated conditions match the lower bounds in dominant scaling without the Gaussian weight assumptions. In our work, we weaken the assumptions in the lower-bound results in \cite{zhang2026gptq} and further extend the analysis to groupwise scaling and rank-constrained multiplicative scaling, as well as their combinations with additive correction.

\subsection{Notation} We use $\|\cdot\|_2$ for the Euclidean norm of
vectors and $\|\cdot\|_F$ for the Frobenius norm
of matrices.
For a matrix $A$, $\rank(A)$ and
$\operatorname{range}(A)$ denote its rank and column
space, respectively, and $\sigma_i(A)$ denotes its
$i$th largest singular value. We write $I_d$ for the $d\times d$ identity matrix,
$\mathbf 1_d$ for the all-ones vector in $\R^d$,
and $\operatorname{diag}(u)$ for the diagonal matrix
with diagonal $u$.
The symbols $\odot$ and $\otimes$ denote entrywise
multiplication and the Kronecker product, respectively. We denote the Euclidean unit ball and its volume by
\[
    B_2^d:=\{x\in\R^d:\norm{x}_2\leq 1\},
    \qquad
    v_d:=\operatorname{vol}_d(B_2^d),
\]
where $\operatorname{vol}_d$ denotes $d$-dimensional
Euclidean volume, including the induced volume on
$d$-dimensional linear subspaces.
For a subset $S$ of a Euclidean space, we write
\[
    \operatorname{dist}(x,S)
    :=\inf_{y\in S}\norm{x-y}_2.
\]
Matrix spaces are identified with Euclidean spaces
by vectorization, under which the Frobenius norm
equals the Euclidean norm.
Distances and volumes of matrix sets are understood
through this identification.

\section{Problem Formulation and Overview of Results}

In this section, we first formulate the approximation problem under the layerwise calibration error. We then define the quantized representation
classes considered in this paper and summarize their corresponding
lower bounds. Finally, we interpret the dependence of the bounds on
quantization precision (bit-width), the auxiliary parameters, and the
calibration data.

\subsection{Layerwise Calibration Error and the Minimax Problem}
\label{subsec:calibration-minimax}
Many post-training quantization methods quantize a neural network one
linear layer at a time, using calibration data to control the change
in each layer's output. Let $W\in\R^{n\times p}$ be the weight matrix
of a linear layer, and let $X\in\R^{M\times n}$ be the batched inputs to
this layer, whose rows are $M$ calibration data vectors (e.g., tokens). Replacing $W$ by a quantized representation $Q\in\R^{n\times p}$ approximates the linear output $XW$ by $XQ$. We measure this approximation by its squared Frobenius error
\begin{equation}
    \norm{XW-XQ}_F^2=\norm{X(W-Q)}_F^2.
    \label{eq:layerwise-calibration-error}
\end{equation}
The objective in~\eqref{eq:layerwise-calibration-error} is used, for example, by
GPTQ~\cite{frantar2022gptq} for weight quantization and by
AWQ~\cite{lin2024awq} for selecting channel scales.
MagR~\cite{zhang2024magr} combines this objective with a penalty
on weight magnitudes during preprocessing.
There are also variants that account for errors accumulated in preceding layers, for example, Qronos~\cite{zhang2026qronos},
QEP~\cite{arai2026quantization}, and
GPTAQ~\cite{li2025gptaq}.

We fix the calibration matrix $X$ and use the unsquared norm in~\eqref{eq:layerwise-calibration-error} as our
approximation error. Let $\mathcal C\subseteq\R^{n\times p}$ be a prescribed class of
quantized weight representations. For a given weight matrix $W$,
the infimum of the calibration error within this class, independently of the algorithm used, is
\[
    \inf_{Q\in\mathcal C}\norm{X(W-Q)}_F.
\]
To fix the scale of the target weights, we restrict $W$ to the
unit Frobenius ball and define the minimax calibration error by
\begin{equation}
    \epsilon_X^*(\mathcal C):=\sup_{\norm{W}_F\leq 1}\inf_{Q\in\mathcal C}\norm{X(W-Q)}_F.
    \label{eq:minimax-calibration-error}
\end{equation}
The inner infimum allows the approximation to be chosen optimally
for each target $W$, while the outer supremum measures the
worst-case error over all matrices in the unit ball.
Thus, a lower bound on $\epsilon_X^*(\mathcal C)$ describes an
approximation limitation of the representation class. It also lower-bounds the worst-case error of every quantization
algorithm whose output belongs to $\mathcal C$.

\subsection{Quantized Representation Classes}\label{subsec:representation-classes}

We consider representations that combine a finite-alphabet matrix
with scaling parameters, additive low-rank corrections, or both. For an integer $B\geq 1$, define
\[
    \mathcal A_B:=\{-B,\ldots,B\},
    \qquad
    L:=|\mathcal A_B|=2B+1.
\]
We write $Q_0$ for a matrix in $\mathcal A_B^{n\times p}$ and use
$b_{\mathcal A}:=\log_2 L$ as a logarithmic measure of the
alphabet size. We formulate our results for the symmetric integer alphabet
$\mathcal{A}_B$ for notational simplicity, but the lower-bound argument applies to any finite
alphabet of cardinality $L\geq 2$. We now define group scaling, additive low-rank correction,
and multiplicative low-rank scaling, followed by the combination
of group scaling and additive correction.

\paragraph{Group scaling.}
Groupwise quantization assigns each group of
weights within a channel its own scale, allowing the quantization range to vary across different groups
\cite{yao2022zeroquant, frantar2022gptq, shao2024omniquant, liu2025spinquant}. Here, we partition each output channel (i.e., each column) of a weight matrix into consecutive groups of $k$ entries, where $k\geq 2$ divides $n$, and let $m=n/k$ be the number of groups within a channel. The corresponding representation class can be written as
\begin{equation}
    \mathcal G_{k,B}
    :=
    \left\{
        Q_0\odot(S\otimes\mathbf 1_k):
        Q_0\in\mathcal A_B^{n\times p},\
        S\in\R^{m\times p}
    \right\}.
    \label{eq:group-scaling-class}
\end{equation}
Each entry $S_{ij}$ provides the
scale for the $i$th group in the $j$th column, giving
$mp=np/k$ scaling parameters. In particular, $k=n$ gives one
scale per output channel, reducing the representation class to standard per-channel quantization.

\paragraph{Additive low-rank correction.}
Additive low-rank matrices are used in
LoRA adaptation~\cite{hu2021lora} and  for quantization
error compensation \cite{dettmers2024qlora, li2024loftq, zhang2025qera, zhang2026gptq}. We consider a globally scaled finite-alphabet matrix together
with a correction matrix of rank at most $r$
\begin{equation}
    \mathcal C_{r,B}^{\mathrm{add}}
    :=
    \left\{
        \Delta Q_0+\Lambda:
        \Delta\in\R,\
        Q_0\in\mathcal A_B^{n\times p},\ \Lambda\in\R^{n\times p},\ 
        \rank(\Lambda)\leq r
    \right\}.
    \label{eq:additive-low-rank-class}
\end{equation}
The scalar $\Delta$ sets the global quantization
scale\footnote{A global scale shared across an entire matrix is widely referred to as per-tensor quantization in the literature.}. When $r=0$, this class reduces to globally scaled
quantization.

\paragraph{Multiplicative low-rank scaling.}
Structured multiplicative scales appear in methods aiming at extreme sub-2-bit or even sub-1-bit quantization where memory is the main bottleneck \cite{xu2024onebit, tang2026breaking, chong2026nanoquant, ichikawa2025more}.
We consider the following representation class
\begin{equation}
    \mathcal M_{t,B}
    :=
    \left\{
        Q_0\odot Z:
        Q_0\in\mathcal A_B^{n\times p},\
        Z\in\R^{n\times p},\
        \rank(Z)\leq t
    \right\}.
    \label{eq:multiplicative-scaling-class}
\end{equation}
Note that for this class, a separate global scale is unnecessary because it can be
absorbed into $Z$ without increasing its rank. We refer the reader to Appendix \ref{app:mul lora derive} for a more detailed discussion of how this representation effectively models certain extreme low-bit quantization methods.

\paragraph{Group scaling with additive low-rank correction.}

Groupwise quantization can also be combined with an additive
low-rank correction, as in
\cite{zhang2024lqer, yao2024exploring, li2024svdquant}.
The corresponding representation class is
\begin{equation}
    \mathcal C_{r,k,B}^{\mathrm{grp+add}}
    :=
    \left\{
        A+\Lambda:
        A\in\mathcal G_{k,B},\
        \Lambda\in\R^{n\times p},\
        \operatorname{rank}(\Lambda)\le r
    \right\}.
    \label{eq:composite-group-class}
\end{equation}

\subsection{Summary of Contributions}\label{subsec:overview-lower-bounds}
We use a common geometric approach to establish
deterministic minimax lower bounds on the layerwise
calibration error for the quantized representation classes
considered here. The bounds make explicit how the approximation limitations depend on the alphabet size, the number and structure of
the auxiliary parameters, and the singular values of the
calibration matrix.

Here, we summarize our results. Recall that $W\in\R^{n\times p}$ and
$X\in\R^{M\times n}$ and that $L=2B+1$.
Let $\rho:=\operatorname{rank}(X)\leq n$, and denote the
positive singular values of $X$ by
\[
    \sigma_1(X)\geq\cdots\geq\sigma_\rho(X)>0.
\]

Our lower bounds hold for each admissible positive integer $\ell\leq \rho $ and depend on a quantity $s_\ell$ which, roughly speaking, counts the number of degrees of freedom induced by the auxiliary parameters. The bounds take the common form
\begin{equation}
    \epsilon_X^*(\mathcal C)
    \geq
    c_{\mathcal C,\ell}\,
    \Gamma_{\mathcal C,\ell}(X)\,
    L^{-\alpha_{\mathcal C,\ell}},
    \qquad
    \alpha_{\mathcal C,\ell}
    :=
    \frac{np}{\ell p-s_\ell}
    \label{eq:overview-lower-bound}.
\end{equation}

The constant $c_{\mathcal C,\ell}>0$ depends on the dimensions
and structural parameters of the representation class,
but is independent of $X$ and $B$.
The spectral factor $\Gamma_{\mathcal C,\ell}(X)$ describes
the dependence on the calibration data and is specified in
Table~\ref{tab:overview-lower-bounds}, as is $s_\ell$.

To express the spectral factors, define the geometric mean
and root mean square of the leading singular values by
\begin{equation}
    g_{X,\ell}
    :=
    \left(
        \prod_{i=1}^{\ell}\sigma_i(X)
    \right)^{1/\ell},
    \qquad
    a_{X,\ell}
    :=
    \left(
        \frac1\ell\sum_{i=1}^{\ell}\sigma_i(X)^2
    \right)^{1/2}.
    \label{eq:calibration-spectral-means}
\end{equation}

In all rows of Table~\ref{tab:overview-lower-bounds}, we need $1\leq\ell\leq\rho$ and
$\ell p-s_\ell>0$. For group scaling, recall that $m=n/k$ denotes the number of groups within a channel. The group-scaling row requires $\rho>m$. Since $s_\ell=pm$ in this case, $\ell p-s_\ell>0$ reduces to $m<\ell\,(\leq\rho)$. While Table~\ref{tab:overview-lower-bounds} shows the specialized group-scaling bound at
$\ell=\rho$ for simplicity, Theorem~\ref{thm:group-additive}
with $r=0$ also gives a bound for every $m<\ell\leq\rho$. For classes that involve group scaling, we require $k\geq 2$ and $k\mid n$.
For classes with an additive correction,
$0\leq r<\min\{\ell,p\}$, and for classes with
multiplicative scaling, $1\leq t<\min\{n,p\}$.

\begin{table}[htbp]
\centering
\small
\setlength{\tabcolsep}{4pt}
\renewcommand{\arraystretch}{1.6}
\caption{Continuous parameter counts and spectral factors
in~\eqref{eq:overview-lower-bound}.
The alphabet exponent is
$\alpha_{\mathcal C,\ell}=np/(\ell p-s_\ell)$.
The group-scaling row presents the specialized bound
at $\ell=\rho$.}
\label{tab:overview-lower-bounds}
\begin{tabular}{@{}lcc@{}}
\toprule
Representation class
& Variables $s_\ell$
& Spectral factor $\Gamma_{\mathcal C,\ell}(X)$ \\
\midrule

\shortstack[l]{
Group scaling ($\ell=\rho$)\\
(Theorem~\ref{thm:group-weighted})
}
&
$\displaystyle \frac{np}{k}$
&
$\displaystyle
    \left(
        \prod_{i=m+1}^{\rho}\sigma_i(X)
    \right)^{\frac{1}{\rho-m}}$
\\
\addlinespace

\shortstack[l]{
Additive correction\\
(Theorem~\ref{thm:additive-low-rank-weighted})
}
&
$1+r(\ell+p-r)$
&
$\displaystyle
    \max\left\{
        \sigma_\ell(X),\,
        g_{X,\ell}
        \left(\frac{g_{X,\ell}}{a_{X,\ell}}\right)^{
            \frac{s_\ell}{\ell p-s_\ell}}
    \right\}$
\\
\addlinespace

\shortstack[l]{
Multiplicative scaling\\
(Theorem~\ref{thm:LR-weighted})
}
&
$t(n+p-t)$
&
$\displaystyle
    \max\left\{
        \sigma_\ell(X),\,
        g_{X,\ell}
        \left(\frac{g_{X,\ell}}{a_{X,\ell}}\right)^{
            \frac{s_\ell}{\ell p-s_\ell}}
    \right\}$
\\
\addlinespace

\shortstack[l]{
Group scaling with\\
additive correction\\
(Theorem~\ref{thm:group-additive})
}
&
$\displaystyle \frac{np}{k}+r(\ell+p-r)$
&
$\displaystyle
    \max\left\{
        \sigma_\ell(X),\,
        g_{X,\ell}
        \left(\frac{g_{X,\ell}}{a_{X,\ell}}\right)^{
            \frac{s_\ell}{\ell p-s_\ell}}
    \right\}$
\\
\addlinespace

\shortstack[l]{
Multiplicative scaling\\
with additive correction\\
(Theorem~\ref{thm:multiplicative-additive})
}
&
$\begin{gathered}
    t(n+p-t)\\
    {}+r(\ell+p-r)
\end{gathered}$
&
$\displaystyle
    \max\left\{
        \sigma_\ell(X),\,
        g_{X,\ell}
        \left(\frac{g_{X,\ell}}{a_{X,\ell}}\right)^{
            \frac{s_\ell}{\ell p-s_\ell}}
    \right\}$
\\

\bottomrule
\end{tabular}
\end{table}

\subsection{Interpretation of the Bounds}
\label{subsec:interpretation-bounds}

For uniform scalar quantization on a fixed interval, the worst-case
absolute error decays like $2^{-b_{\mathcal A}}$, where
$b_{\mathcal A} = \log_2 L$ is the bit-width (i.e., number of bits) of the quantization alphabet.
When scales or other auxiliary parameters lead to a factor
$2^{-\alpha b_{\mathcal A}}$ in a lower bound, we interpret
$\alpha b_{\mathcal A}$ as the effective bit-width in that bound.

Below, we first take $X^\top X=I_n$ to isolate the effect of these
parameters.  We then return to general calibration data and compare the bounds obtained
from the leading $\ell$ singular directions of $X$. The choice of
$\ell$ balances a spectral factor due to $X$ against the rate of decay with
alphabet size, which is governed by the dimension gap
$\ell p-s_\ell$. In turn, the spectral factor depends on
$(g_{X,\ell}/a_{X,\ell})^2$, the ratio of the geometric mean to
the arithmetic mean of the leading $\ell$ squared singular
values. At fixed energy in those directions, this ratio is largest
when the energy is spread evenly. Its appearance suggests that
small calibration error may be easier to attain when most of the
energy is concentrated in a few directions, because the loss gives
less weight to errors in the remaining directions. 

\paragraph{Effective bit-width.}
To compare the alphabet dependence across representation classes, let us first
consider the simple case of isotropic calibration data satisfying $X^\top X=I_n$.
Then $\rho=n$, and every spectral factor in
Table~\ref{tab:overview-lower-bounds} equals one at $\ell=n$.
Here, we take $\ell=n$ whenever the assumptions of the corresponding
theorem are satisfied.

Since $L=2^{b_{\mathcal A}}$, the alphabet factor in
\eqref{eq:overview-lower-bound} can be written as
$L^{-\alpha_{\mathcal C,n}}
=2^{-\alpha_{\mathcal C,n}b_{\mathcal A}}$.
This motivates defining the \textit{effective bit-width}
appearing in the lower bound by
\begin{equation}
    b_{\mathrm{eff}}(\mathcal C)
    :=
    \alpha_{\mathcal C,n}\,b_{\mathcal A}
    =
    \frac{np}{np-s_n}\,b_{\mathcal A}.
    \label{eq:effective-bit-width}
\end{equation}
The bound then becomes
\[
    \epsilon_X^*(\mathcal C)
    \geq
    c_{\mathcal C,n}\,
    2^{-b_{\mathrm{eff}}(\mathcal C)}.
\]
At a fixed alphabet size, scaling and correction parameters
provide additional freedom to approximate the target weights.
The effective bit-width expresses how the number of these
parameters enters the alphabet exponent in our lower bound.
In particular, the difference between $b_{\mathrm{eff}}(\mathcal C)$
and $b_{\mathcal A}$ is
\[
    b_{\mathrm{eff}}(\mathcal C)-b_{\mathcal A}
    =
    \frac{s_n}{np-s_n}\,b_{\mathcal A}.
\]
When $s_n$ is small relative to the number of weights $np$,
this difference is approximately $(s_n/(np))b_{\mathcal A}$.
Thus, the change in the exponent depends on how many
adjustable parameters are available per weight. For square weight matrices, $n=p$, Table~\ref{tab:effective-bit-widths} gives the resulting
ratios $b_{\mathrm{eff}}(\mathcal C)/b_{\mathcal A}$.
These follow by substituting the parameter counts from
Table~\ref{tab:overview-lower-bounds}
into~\eqref{eq:effective-bit-width}. 

We can use these ratios to compare group size with correction rank. For a square weight matrix of width $n$, a group size
of $k$ gives $n^2/k$ scales. A rank-$r$ additive correction with a global scale uses $1+r(2n-r)$ variables, or approximately $2nr$ when $r$ is small compared with $n$. Thus, choosing $r\approx n/(2k)$ gives approximately the same parameter count and a similar effective bit-width. When the parameter counts agree exactly, the two representation structures have the same effective bit-width and the same dependence on alphabet size in our lower bounds.

\begin{table}[htbp]
    \centering
    \small
    \renewcommand{\arraystretch}{1.7}
    \begin{tabular}{@{}lc@{}}
        \toprule
        Representation class
        & $b_{\mathrm{eff}}(\mathcal C)/b_{\mathcal A}$ \\
        \midrule

        Group scaling
        & $\displaystyle \frac{k}{k-1}$ \\

        Additive low-rank correction
        & $\displaystyle
            \frac{1}{(1-r/n)^2-1/n^2}$ \\

        Rank-constrained multiplicative scaling
        & $\displaystyle
            \frac{1}{(1-t/n)^2}$ \\

        Group scaling with additive correction
        & $\displaystyle
            \frac{1}{(1-r/n)^2-1/k}$ \\

        Multiplicative scaling with additive correction
        & $\displaystyle
            \frac{1}{(1-t/n)^2+(1-r/n)^2-1}$ \\

        \bottomrule
    \end{tabular}
    \caption{Effective bit-width ratios under isotropic
    calibration, $X^\top X=I_n$, for square weight matrices,
    $n=p$. The expressions apply under the corresponding
    rank and grouping conditions and require positive
    denominators.}
    \label{tab:effective-bit-widths}
\end{table}

\paragraph{General calibration data.}
The comparison above uses isotropic calibration data, for
which weight errors of the same norm produce output errors
of the same norm. For general calibration data, which is the more interesting setting, the effect
also depends on the direction of the error. If a weight column has rounding error $e$, the corresponding error in the layer outputs is $Xe$. The singular values of $X$ therefore measure how strongly the calibration data detect errors in different directions. 

For the last four rows of Table~\ref{tab:overview-lower-bounds}, $\ell$ specifies how many leading singular directions are retained in the bound. Fix an admissible choice of $\ell$. Fixing the root mean square $a_{X,\ell}$ fixes the total energy in the leading
$\ell$ directions. If their singular values are equal, then
$g_{X,\ell}/a_{X,\ell}=1$ and the spectral factor $\Gamma_{\mathcal C,\ell}(X)$ equals $a_{X,\ell}$. If $\ell\geq 2$ and the smallest retained singular value tends to zero at the same total energy, both
$\sigma_\ell(X)$ and $g_{X,\ell}$ tend to zero. The spectral
factor $\Gamma_{\mathcal C,\ell}(X)$ for this choice of $\ell$ then tends to zero as well. Thus the bound distinguishes between data matrices according to their singular value decay.

For the bounds in the last four rows of
Table~\ref{tab:overview-lower-bounds}, we may choose any
$1\leq\ell\leq\rho$ satisfying the assumptions of the
corresponding theorem. Choosing a smaller $\ell$ excludes some of the smallest singular values from the spectral factor, but also reduces the dimension gap $\ell p-s_\ell$ and increases the
alphabet exponent. The choice of $\ell$ thus balances the spectral
factor against the alphabet dependence.

We may take the largest lower bound over all admissible
choices, comparing the full right-hand sides
of~\eqref{eq:overview-lower-bound}, including their
constants. For example, suppose the first $d$ singular values of $X$ equal
one and the remaining positive singular values are small. If $d$
is admissible, then $\Gamma_{\mathcal C,d}(X)=1$, so
\[
    \epsilon_X^*(\mathcal C)
    \geq c_{\mathcal C,d}L^{-np/(dp-s_d)}.
\]
At fixed $L$, the lower bound obtained from each $\ell>d$ tends
to zero as the remaining singular values tend to zero. Thus,
when the singular values after the first $d$ are sufficiently
small, $\ell=d$ gives a stronger lower bound than every larger
choice of $\ell$. Whenever $d$ is admissible, choosing $\ell=d$ gives a spectral factor of one, regardless of how small the remaining singular
values are. The bound thus retains the approximation limitation
on the $d$ directions that the calibration data measure well.

The spectral factors also suggest a direction for improving
theoretical algorithmic guarantees. Several existing PTQ upper bounds involve arithmetic means of singular values or their squares
\cite{chee2023quip,zhang2025provable}. Our lower bounds also involve geometric means, as shown in Table~\ref{tab:overview-lower-bounds}. When the singular values vary widely, their
geometric mean can be much smaller than their arithmetic mean or root mean square. This difference motivates studying whether quantization algorithms can achieve a sharper dependence on the
calibration spectrum, and whether their upper bounds
can match our lower bounds for the same representation classes.

Section~\ref{sec:group-scaling} establishes the
group-scaling bound by a direct volume comparison.
Section~\ref{sec:covering} presents the geometric argument
based on the covering estimates in~\cite{zhang2025covering}.
We apply this argument to additive low-rank correction and
multiplicative low-rank scaling in
Subsections~\ref{subsec:additive-low-rank}
and~\ref{subsec:multiplicative-scaling}, respectively. We then consider combinations of additive low-rank correction with group scaling in Section~\ref{sec:group-additive}
and with multiplicative low-rank scaling in Appendix~\ref{sec:multiplicative-additive}.

\section{Group Scaling and Spectral Tails}\label{sec:group-scaling}
We begin with the group-scaling class $\mathcal G_{k,B}$. A common motivation for groupwise quantization is that
different groups of weights can have different ranges,
so each group benefits from its own quantization scale.
The calibration data give an additional reason for using
separate scales. For a weight column $w$ and its approximation
$q$, the calibration error $\|X(w-q)\|_2$ depends on where
the weight errors occur. Errors of the same size in different
entries can affect the layer's outputs by different amounts.
Thus, even groups with similar weight ranges may favor
different scales when minimizing calibration error.
Our lower bound accounts for this role of calibration by
showing how the number of group scales and the calibration
spectrum \emph{together} constrain the best attainable accuracy
in the worst case.

This distinction matters even when preprocessing makes
weight magnitudes more uniform. For example,
QuIP~\cite{chee2023quip} uses orthogonal rotations to
spread large weight entries across coordinates.
For a fixed orthogonal rotation $R$, the layer output can be written as $XW=(XR)(R^\top W)$. Such a rotation can change the weight ranges, while preserving the singular values of the calibration data matrix. Theorem~\ref{thm:group-weighted} gives the same worst-case lower bound for group scaling for every fixed rotation mapping $W\mapsto R^\top W$. The spectral limitation identified by the bound thus persists under these fixed rotations.

We establish the bound using a direct volume comparison.
For each fixed quantized column, varying its $m=n/k$
group scales generates a subspace of calibration outputs
of dimension at most $m$. Taking the union over the finitely many quantized columns
gives a finite union of subspaces.
We compare the volumes of neighborhoods of these subspaces
with the volume of the ellipsoid of target outputs generated
by $X$. This yields a lower bound involving the alphabet
size, the number of group scales, and the singular values
from index $m+1$ through $\operatorname{rank}(X)$.

Let $\rho:=\rank(X)$, and denote the positive singular values
of $X$ by $\sigma_1(X)\geq\cdots\geq\sigma_\rho(X)>0.$ The following theorem bounds the minimax calibration error
for group scaling when the calibration data rank $\rho$ exceeds
the number $m=n/k$ of scales per column.
\begin{theorem}[Minimax lower bound for group scaling]\label{thm:group-weighted}
Let $k\geq 2$ divide $n$, and set $m:=n/k$.
Let $X\in\R^{M\times n}$ have rank $\rho>m$, with positive
singular values $ \sigma_1(X)\geq\cdots\geq\sigma_\rho(X)>0.$ For every integer $B\geq 1$, with $L=2B+1$, we have
\begin{equation}
    \epsilon_X^*(\mathcal G_{k,B})
    \geq
    C_{\rho,m}
    \left(
        \prod_{i=m+1}^{\rho}\sigma_i(X)
    \right)^{\frac{1}{\rho-m}}
    L^{-\frac{n}{\rho-m}},
    \label{eq:group-scaling-lower-bound}
\end{equation}
where
\[
    C_{\rho,m}
    :=
    \left(
        \frac{v_\rho}{v_m v_{\rho-m}}
    \right)^{\frac{1}{\rho-m}}
    \geq
    \sqrt{\frac{\rho-m}{e\rho}},
\]
and $v_d$ denotes the volume of the Euclidean unit ball
in $\R^d$.
\end{theorem}

The difference $\rho-m$ measures the gap between the dimension
of the calibration target space and the degrees of freedom
from the group scales. For each fixed quantized column, the $m$
scales generate a subspace of dimension at most $m$, whereas
the calibration ellipsoid has dimension $\rho$. There are
$L^n$ possible quantized columns, giving at most $L^n$ such
subspaces. When $\rho>m$, this finite collection cannot
approximate every point of the ellipsoid arbitrarily well.
The balance between the number of discrete choices and the
remaining dimension $\rho-m$ produces the alphabet factor
$L^{-n/(\rho-m)}$.

The spectral term $ \left(\prod_{i=m+1}^{\rho}\sigma_i(X)\right)^{1/(\rho-m)}$ is the geometric mean of the $\rho-m$ smallest positive singular values of $X$. These singular values measure how strongly the calibration data detect weight errors in the corresponding directions. If these values remain large, the bound forces a larger worst-case calibration error. If some are small, errors in the corresponding directions have less effect on the layer outputs, and the lower bound weakens.

In particular, when $X^\top X=I_n$, all singular values equal
one, and the bound simplifies to
\[
    \epsilon_X^*(\mathcal G_{k,B})
    \geq
    \frac{1}{\sqrt{2e}}L^{-k/(k-1)}
    =
    \frac{1}{\sqrt{2e}}\,
    2^{-b_{\mathcal A}k/(k-1)}.
\]
This expression makes the roles of precision and grouping
explicit. The lower bound decreases exponentially with
$b_{\mathcal A}$. At a fixed alphabet size, smaller groups
provide more independent scales and weaken this lower bound:
the exponent equals $2$ when $k=2$ and approaches $1$ for
large groups.

The condition $\rho>m$ is needed for this volume argument.
When $\rho\leq m$, the argument gives no positive lower bound.
\begin{proof}[Proof of Theorem~\ref{thm:group-weighted}]
Set $d:=\rho-m$ and $V:=\operatorname{range}(X)$.
The possible outputs of a single weight column are the ellipsoid
\[
    \mathcal E
    :=
    \{Xw:\norm{w}_2\leq 1\}
    \subset V,
\]
whose $\rho$-dimensional volume is
\[
    \operatorname{vol}_\rho(\mathcal E)
    =
    v_\rho\prod_{i=1}^{\rho}\sigma_i(X).
\]
For each fixed $q_0\in\mathcal A_B^n$, define
\[
    S_{q_0}
    :=
    \left\{
        X\bigl(q_0\odot(s\otimes\mathbf 1_k)\bigr):
        s\in\R^m
    \right\}.
\]
Since the above expression depends linearly on $s$,
$S_{q_0}$ is a subspace of $V$ of dimension at most $m$.
Thus, the calibrated outputs of group-scaled columns form
a union of at most $L^n$ subspaces.

Fix $\varepsilon>\epsilon_X^*(\mathcal G_{k,B})$.
For every $w\in\R^n$ with $\norm{w}_2\leq 1$, the matrix
$W=[w,0,\ldots,0]$ satisfies $\norm{W}_F\leq 1$.
By the definition of the minimax error, there exists
$Q\in\mathcal G_{k,B}$ such that
$\norm{X(W-Q)}_F<\varepsilon$.
In particular, the first column of $XQ$ lies within
Euclidean distance $\varepsilon$ of $Xw$. Consequently,
\[
    \mathcal E
    \subseteq
    \bigcup_{q_0\in\mathcal A_B^n}
    \{y\in V:\operatorname{dist}(y,S_{q_0})\leq\varepsilon\}.
\]

We next bound how much of $\mathcal E$ can lie within
distance $\varepsilon$ of any one of these subspaces.
Let $S\subset V$ have dimension at most $m$, enlarge it
to an $m$-dimensional subspace $T\subset V$, and let $P_T$
denote the orthogonal projection onto $T$.
For every $y\in\mathcal E$ with
$\operatorname{dist}(y,S)\leq\varepsilon$, its projection
lies in $P_T\mathcal E$, while its component orthogonal
to $T$ has norm at most $\varepsilon$.
Fubini's theorem therefore gives
\begin{align*}
    \operatorname{vol}_\rho
    \bigl(
        \mathcal E\cap
        \{y\in V:\operatorname{dist}(y,S)\leq\varepsilon\}
    \bigr)&\leq \operatorname{vol}_\rho
    \bigl(
        \mathcal E\cap
        \{y\in V:P_{T}y\in P_T\mathcal E,\ \norm{P_T^\perp{y}}\leq\varepsilon\}
    \bigr) \\
    &\leq
    \operatorname{vol}_m(P_T\mathcal E)\,
    v_d\varepsilon^d\\
    &\leq
    v_m v_d
    \left(\prod_{i=1}^{m}\sigma_i(X)\right)
    \varepsilon^d.
\end{align*}
The last inequality follows because the semiaxes of the
projected ellipsoid $P_T\mathcal E$ are bounded termwise
by $\sigma_1(X),\ldots,\sigma_m(X)$.

Since at most $L^n$ such neighborhoods cover $\mathcal E$,
we obtain
\[
    v_\rho\prod_{i=1}^{\rho}\sigma_i(X)
    \leq
    L^n v_m v_d
    \left(\prod_{i=1}^{m}\sigma_i(X)\right)
    \varepsilon^d.
\]
Canceling the first $m$ singular values and rearranging gives
\[
    \varepsilon
    \geq
    \left(\frac{v_\rho}{v_m v_d}\right)^{1/d}
    \left(
        \prod_{i=m+1}^{\rho}\sigma_i(X)
    \right)^{1/d}
    L^{-n/d}.
\]
Letting $\varepsilon\downarrow
\epsilon_X^*(\mathcal G_{k,B})$ proves the claimed lower bound.
The standard estimate
$C_{\rho,m}\geq\sqrt{(\rho-m)/(e\rho)}$
is established in Appendix~\ref{app:group-scaling-constant}.
\end{proof}
\section{A Common Geometric Lower-Bound Argument}\label{sec:covering}
The argument in Section~\ref{sec:group-scaling} uses the fact
that fixing the quantized entries gives a linear family of
group scales. The remaining representation classes involve
low-rank matrix parameters, which generally produce nonlinear
families. We now develop a common covering and volume argument
for these classes.

{The matrices $XW$ with $\|W\|_F\leq 1$ form an ellipsoid. For each
$Q_0\in\mathcal A_B^{n\times p}$, we use polynomial maps to describe
the matrices $XQ$ obtained by varying the scaling and correction
parameters. Covering estimates for these polynomial images bound
how many Frobenius balls of radius $\varepsilon$ suffice to cover
the matrices $XQ$ within distance $\varepsilon$ of the ellipsoid.
If every point of the ellipsoid lies within $\varepsilon$ of some
admissible $XQ$, the triangle inequality shows that doubling the
radii covers the ellipsoid. We sum the covering count over the
$L^{np}$ choices of $Q_0$. If the sum of the volumes of the enlarged
balls is smaller than the volume of the ellipsoid in its span, then
some $W$ with $\|W\|_F\leq 1$ satisfies
$\|X(W-Q)\|_F\geq\varepsilon$ for every $Q\in\mathcal C$.

We first describe the ellipsoid and show how projecting onto the
leading left singular directions of $X$ gives a lower bound on
the full calibration error. We then state the covering estimates
for polynomial images and give the parameterizations for low-rank
matrices. We combine these ingredients in a general lower-bound
proposition that we apply to the representation classes in the
following sections.}


\subsection{Target Set Geometry and Spectral Reduction}
\label{subsec:calibration-geometry}

We first express the calibration problem in singular-vector
coordinates. Restricting to a leading singular subspace then
gives an approximation problem whose worst-case error is a
lower bound for the original minimax error.

Let $\rho:=\operatorname{rank}(X)\geq 1$, and write the compact
singular value decomposition
\[
    X=U\Sigma V^\top,
    \qquad
    \Sigma
    =
    \operatorname{diag}
    \bigl(\sigma_1(X),\ldots,\sigma_\rho(X)\bigr),
\]
where $U\in\R^{M\times\rho}$ and $V\in\R^{n\times\rho}$
have orthonormal columns, and
$\sigma_1(X)\geq\cdots\geq\sigma_\rho(X)>0$.
For $1\leq\ell\leq\rho$, let $U_\ell$ and $V_\ell$ contain
the first $\ell$ columns of $U$ and $V$, respectively, and let
$\Sigma_\ell$ be the leading $\ell\times\ell$ block of $\Sigma$.
Define the projected calibration data
\[
    T_\ell:=U_\ell^\top X=\Sigma_\ell V_\ell^\top.
\]

Consider target matrices of the form $W=V_\ell Y$, where
$Y\in\R^{\ell\times p}$ and $\norm{Y}_F\leq 1$.
Since $V_\ell$ has orthonormal columns,
$\norm{W}_F=\norm{Y}_F$.
Moreover, for every approximant $A\in\R^{n\times p}$,
\[
    \norm{X(W-A)}_F
    \geq
    \norm{U_\ell^\top X(W-A)}_F
    =
    \norm{\Sigma_\ell Y-T_\ell A}_F.
\]
The projected targets therefore form the ellipsoid
\begin{equation}
    E_\ell
    :=
    \left\{
        \Sigma_\ell Y:
        Y\in\R^{\ell\times p},\
        \norm{Y}_F\leq 1
    \right\}.
    \label{eq:projected-target-ellipsoid}
\end{equation}
For a representation class $\mathcal C$, define its projected
outputs by
\begin{equation}\label{eq:projected-outputs}
    \mathcal V_\ell(\mathcal C)
    :=
    \{T_\ell A:A\in\mathcal C\}.
\end{equation}

{Fix $Y$ with $\norm{Y}_F\leq 1$. Since $V_\ell$ has orthonormal
columns, $W=V_\ell Y$ lies in the unit Frobenius ball and is
included in the supremum defining $\epsilon_X^*(\mathcal C)$.
Applying $U_\ell^\top$ to each column of the error can only
decrease its Euclidean norm. This holds for every $A\in\mathcal C$,
so taking the infimum gives
\[
\begin{aligned}
\epsilon_X^*(\mathcal C)
&\geq \inf_{A\in\mathcal C}\norm{X(V_\ell Y-A)}_F\\
&\geq \inf_{A\in\mathcal C}\norm{U_\ell^\top X(V_\ell Y-A)}_F\\
&= \inf_{A\in\mathcal C}\norm{\Sigma_\ell Y-T_\ell A}_F\\
&= \operatorname{dist}\bigl(\Sigma_\ell Y,\mathcal V_\ell(\mathcal C)\bigr).
\end{aligned}
\]
Taking the supremum over $\norm{Y}_F\leq 1$ gives

\begin{equation}
    \epsilon_X^*(\mathcal C)
    \geq
    \sup_{Z\in E_\ell}
    \operatorname{dist}
    \bigl(Z,\mathcal V_\ell(\mathcal C)\bigr),
    \label{eq:spectral-reduction}
\end{equation}
since $\Sigma_\ell Y$ ranges over
$E_\ell$.}
Thus, a lower bound for the projected problem is also
a lower bound for the original problem. Since
\eqref{eq:spectral-reduction} holds for every $\ell$, we may
maximize the resulting bounds over the admissible choices
of $\ell$.

We next characterize the geometry of $E_\ell$.
Set $D_\ell:=\ell p$ and identify $\R^{\ell\times p}$
isometrically with $\R^{D_\ell}$.
The semiaxes of $E_\ell$ are
$\sigma_1(X),\ldots,\sigma_\ell(X)$, each repeated $p$ times.
Define their geometric mean and root mean square as in~\eqref{eq:calibration-spectral-means}. It follows that
\begin{equation}
    \operatorname{vol}_{D_\ell}(E_\ell)
    =
    v_{D_\ell}g_{X,\ell}^{D_\ell},
    \qquad
    \sigma_\ell(X)B_2^{D_\ell}\subseteq E_\ell,
    \label{eq:calibration-ellipsoid-geometry}
\end{equation}
where $B_2^d$ is the Euclidean unit ball in $\R^d$ and
$v_d$ is its volume.

The covering estimates in the next subsection, using tools from~\cite{zhang2025covering},  
{depend on the side length of a cube
containing the projected outputs we need to cover. If a cube of
side length $2a$ contains $E_\ell$, enlarging it to side length
$2(a+\varepsilon)$ contains every $T_\ell A$ within Frobenius
distance $\varepsilon$ of $E_\ell$. The following lemma shows
that, allowing the cube to rotate, the smallest possible $a$ is
the root mean square of the semiaxis lengths of $E_\ell$.}


\begin{lemma}[Cube containment]
\label{lem:cube-radius}
Let $E\subset\R^D$ be a centered, full-dimensional ellipsoid
with semiaxes $\mu_1,\ldots,\mu_D>0$, and set
\[
    a:=\left(\frac1D\sum_{i=1}^{D}\mu_i^2\right)^{1/2}.
\]
There exists an orthogonal matrix $R\in\R^{D\times D}$
such that
\[
    RE\subseteq a[-1,1]^D.
\]
The radius $a$ is optimal in the sense that no orthogonal change of
coordinates can place $E$ inside a centered cube
of smaller radius.
\end{lemma}
\begin{proof}The proof is given in Appendix~\ref{app:cube-radius}.\end{proof}
For the calibration ellipsoid $E_\ell$, each
$\sigma_i(X)$ appears as a semiaxis $p$ times,
so their root mean square is $a_{X,\ell}$.
Applying Lemma~\ref{lem:cube-radius}, we obtain an
orthogonal matrix $R_\ell$ satisfying
\[
    R_\ell E_\ell
    \subseteq
    a_{X,\ell}[-1,1]^{D_\ell}.
\]
{Applying the same orthogonal transformation to $E_\ell$ and
$\mathcal V_\ell(\mathcal C)$ preserves the Frobenius distances
in~\eqref{eq:spectral-reduction}. Since the transformed ellipsoid
lies in $a_{X,\ell}[-1,1]^{D_\ell}$, every transformed output
within distance $\varepsilon$ of it lies in
$(a_{X,\ell}+\varepsilon)[-1,1]^{D_\ell}$. We apply the covering
estimates to the transformed outputs inside this larger cube.}


\subsection{Covering Polynomial Representation Families}\label{subsec:polynomial-coverings}
We use the covering estimates of~\cite{zhang2025covering}
to control the projected approximation sets.
\begin{definition}[Covering number]
\label{def:covering-number}
For $T\subseteq\R^D$ and $\eta>0$, the covering number
$\mathcal N(T,\eta)$ is the smallest nonnegative integer $N$
for which there exist centers $c_1,\ldots,c_N\in\R^D$ satisfying
\[
    T\subseteq
    \bigcup_{i=1}^{N}
    \bigl(c_i+\eta B_2^D\bigr).
\]
The centers are allowed to lie outside $T$, and we set $\mathcal N(T,\eta)=\infty$ if no finite cover exists.

\end{definition}

For sets of matrices, we use the same notation for coverings
in the Frobenius norm, which is equivalent to Euclidean coverings after vectorization.

The projected representation classes $\mathcal V$ considered
below are contained in finite unions of polynomial images
of the following form:
\begin{equation}
    \mathcal V
    \subseteq
    \bigcup_{Q_0\in\mathcal A_B^{n\times p}}
    \bigcup_{j=1}^{J}
    \operatorname{Im}(\Phi_{Q_0,j}),
    \label{eq:polynomial-representation-families}
\end{equation}
where each
$\Phi_{Q_0,j}:\R^s\to\R^D$
has coordinate functions that are polynomials of degree at
most two. The index $Q_0$ describes the quantized entries,
and $j$ indexes a finite collection of parameterizations
for the continuous parameters. Thus,
\eqref{eq:polynomial-representation-families} involves at
most $JL^{np}$ polynomial images.
These images may be unbounded, so we estimate their
covering numbers after intersecting them with a bounded
cube. The following corollary of ~\cite[Theorem~2.6]{zhang2025covering} provides the estimate we need.
\begin{corollary}[Covering a polynomial image in a cube]\label{cor:zk-polynomial-image}
Let $1\leq s\leq D$, and let
$\Phi:\R^s\to\R^D$ be a polynomial map whose coordinate
functions have degree at most two.
There is a constant $K_{D,s}\geq 1$, depending only on
$D$ and $s$, such that, for every $R>0$ and
$0<\eta\leq 2R$,
\begin{equation}
    \mathcal N\!\left(
        \operatorname{Im}(\Phi)\cap R[-1,1]^D,\eta
    \right)
    \leq
    K_{D,s}\left(\frac{R}{\eta}\right)^s,
    \label{eq:polynomial-image-covering}
\end{equation}
where
\[
    K_{D,s}
    :=
    8\cdot7^{s+D-1}
    \left(2sD^{3/2}\right)^s.
\]
\end{corollary}
\begin{proof}The proof is given in Appendix~\ref{app:polynomial-covering}. \end{proof}


For a family satisfying
\eqref{eq:polynomial-representation-families} with
$1\leq s\leq D$, covering each truncated image separately gives
\begin{equation}
    \mathcal N\!\left(
        \mathcal V\cap R[-1,1]^D,\eta
    \right)
    \leq
    JL^{np}K_{D,s}\left(\frac{R}{\eta}\right)^s,
    \qquad 0<\eta\leq 2R.
    \label{eq:polynomial-union-covering}
\end{equation}
This illustrates the contribution of the finite alphabet,
through $L^{np}$, and that of the continuous parameters,
through the exponent $s$.

A common source of the polynomial maps in
\eqref{eq:polynomial-representation-families} is the set of
low-rank matrices. The following parameterizations will be
used for both additive corrections and multiplicative scales.
\begin{lemma}[Polynomial parameterizations of low-rank matrices]
\label{lem:low-rank-parameterizations}
Let $u,v$ be positive integers and let $r$ be an integer
satisfying $0\leq r<\min\{u,v\}$. Define
\[
    \chi_{u,v,r}
    :=
    \min\left\{
        \binom{u}{r},\binom{v}{r}
    \right\}.
\]
The set
\[
    \mathcal R_r^{u,v}
    :=
    \{Z\in\R^{u\times v}:\operatorname{rank}(Z)\leq r\}
\]
is a union of at most $\chi_{u,v,r}$ images of polynomial
maps
\[
    \Psi_j:\R^{r(u+v-r)}\longrightarrow\R^{u\times v},
\]
each of degree at most two.
When $r=0$, a single constant map with value zero suffices.
\end{lemma}
\begin{proof}[Proof sketch]The construction uses spanning rows or columns.
For $r\geq 1$ and $Z\in \mathcal{R}_r^{u,v}$, choose $r$ rows that span the row space of
$Z$ and permute them to the top. In these coordinates,
the polynomial map is
\begin{equation}
    (R_0,Y)
    \longmapsto
    \begin{pmatrix}
        R_0\\
        YR_0
    \end{pmatrix},
    \qquad
    R_0\in\R^{r\times v},
    \quad
    Y\in\R^{(u-r)\times r}.
    \label{eq:low-rank-polynomial-map}
\end{equation}
It uses $rv+(u-r)r=r(u+v-r)$ parameters and has degree at most two.
The possible choices of spanning rows give
$\binom{u}{r}$ maps, and the analogous column construction
gives $\binom{v}{r}$ maps. The complete argument, also handling matrices of rank smaller than $r$, is given in Appendix~\ref{app:low-rank-parameterizations}.\end{proof}
\subsection{A Common Volume Comparison Argument}\label{subsec:common-volume-comparison}
We now combine the geometry of the target ellipsoid with
the covering estimates for polynomial images.
{Suppose every point $T_\ell W$ in the ellipsoid  $E_\ell$ of \eqref{eq:projected-target-ellipsoid} is within
$\varepsilon$ of some projected  $T_\ell A$ in one of the polynomial images $\mathcal{V}_\ell(\mathcal{C})$ defined in  \eqref{eq:projected-outputs}. 
    For example, fixing the alphabet matrix
$Q_0$ and varying the scale $\Delta$ and low-rank factors $F$
and $G$ gives outputs of the form
$T_\ell(\Delta Q_0+FG^\top)$. We cover the portions of these
images within distance $\varepsilon$ of $E_\ell$ by balls of
radius $\varepsilon$. Each $T_\ell W$ is then within
$\varepsilon$ of a $T_\ell A$ that is itself within
$\varepsilon$ of a ball center. By the triangle inequality,
the same centers cover $E_\ell$ with balls of radius
$2\varepsilon$. The volume of $E_\ell$ bounds the number of
balls required from below, and
\eqref{eq:polynomial-union-covering} bounds the number used
from above. The following proposition turns this comparison
into a lower bound on the worst-case error when each
polynomial map has fewer parameters than the dimension of
the ellipsoid.} 

\begin{proposition}[Volume comparison for polynomial images]
\label{prop:common-volume-comparison}
Let $E\subset\R^D$ be a centered, full-dimensional ellipsoid
with semiaxes
$\mu_1\geq\cdots\geq\mu_D>0$, and define
\[
    g:=\left(\prod_{i=1}^{D}\mu_i\right)^{1/D},
    \qquad
    a:=\left(\frac1D\sum_{i=1}^{D}\mu_i^2\right)^{1/2}.
\]
Let $1\leq s<D$ and $J\geq 1$ be integers.
Suppose that $\mathcal V\subseteq\R^D$ is contained in a
union of at most $JL^{np}$ images of polynomial maps
$\R^s\to\R^D$, each with coordinate functions of degree
at most two. Then
\begin{equation}
    \sup_{y\in E}\operatorname{dist}(y,\mathcal V)
    \geq
    C(D,s,J)
    \max\left\{
        \mu_D,\,
        g\left(\frac ga\right)^{s/(D-s)}
    \right\}
    L^{-np/(D-s)},
    \label{eq:common-volume-lower-bound}
\end{equation}
where
\[
    C(D,s,J)
    :=
    \left(
        2^{D+s}J K_{D,s}
    \right)^{-1/(D-s)},
\]
and $K_{D,s}$ is the explicit covering constant in
Corollary~\ref{cor:zk-polynomial-image}.
\end{proposition}


\begin{proof}
The conclusion is immediate if $\mathcal V$ is empty,
so assume that $\mathcal V$ is nonempty.
We first prove the bound involving $g$.
Set
\[
    \delta:=\sup_{y\in E}\operatorname{dist}(y,\mathcal V).
\]
Lemma~\ref{lem:cube-radius} gives an orthogonal change of
coordinates under which
\[
    E\subseteq a[-1,1]^D.
\]
{We apply the same orthogonal transformation to the image of each polynomial map. This preserves distances to the ellipsoid and gives polynomial maps of the same degree in the same variables.} 
We therefore work in these coordinates.

Since $g\leq a$, $L\geq 1$, and
$C(D,s,J)\leq 1$, the proposed bound involving
$g$ is at most $a$. It thus holds immediately if
$\delta\geq a$.
Suppose that $\delta<a$, and fix
$\delta<\varepsilon\leq a$.

For every $y\in E$, there exists $v\in\mathcal V$ with
$\norm{y-v}_2<\varepsilon$.
Moreover,
\[
    \norm{v}_\infty
    \leq
    \norm{y}_\infty+\norm{v-y}_2
    \leq a+\varepsilon
    \leq 2a.
\]
Thus, only the portion of $\mathcal V$ inside
$2a[-1,1]^D$ is needed to approximate $E$.
An $\varepsilon$-cover of this portion gives a
$2\varepsilon$-cover of $E$ by the triangle inequality.

The ellipsoid has volume
$\operatorname{vol}_D(E)=v_Dg^D$, while a ball of radius
$2\varepsilon$ has volume $v_D(2\varepsilon)^D$.
Consequently, any $2\varepsilon$-cover of $E$ requires
at least $(g/(2\varepsilon))^D$ balls.
Combining this observation with
\eqref{eq:polynomial-union-covering}, applied with cube
radius $R=2a$, gives
\begin{equation}
    \left(\frac{g}{2\varepsilon}\right)^D
    \leq
    \mathcal N(E,2\varepsilon)
    \leq
    JL^{np}K_{D,s}
    \left(\frac{2a}{\varepsilon}\right)^s.
    \label{eq:common-covering-comparison}
\end{equation}
Rearranging gives
\[
    \varepsilon^{D-s}
    \geq
    \frac{g^D}
    {2^{D+s}J K_{D,s}a^s}
    L^{-np}.
\]
Since $D>s$, letting $\varepsilon\downarrow\delta$ proves
\[
    \delta
    \geq
   C(D,s,J)
    g\left(\frac ga\right)^{s/(D-s)}
    L^{-np/(D-s)}.
\]

Finally, the ellipsoid contains the ball
$\mu_D B_2^D$.
Applying the bound just proved to this ball, whose
geometric mean and root mean square of the semiaxes
both equal $\mu_D$, gives
\[
    \delta
    \geq
    \sup_{y\in\mu_D B_2^D}
    \operatorname{dist}(y,\mathcal V)
    \geq
    C(D,s,J)\mu_D L^{-np/(D-s)}.
\]
Taking the larger of the two bounds proves
\eqref{eq:common-volume-lower-bound}.
\end{proof}
\section{Additive Correction and Multiplicative Scaling using Low-Rank Matrices}
We now apply the common geometric argument to additive
low-rank correction and rank-constrained multiplicative
scaling. For each fixed finite-alphabet matrix,
Lemma~\ref{lem:low-rank-parameterizations} provides
polynomial parameterizations of degree at most two.
Their parameter counts and number of images determine
the lower bounds through
Proposition~\ref{prop:common-volume-comparison}.
%
In what follows, we give the full argument for additive
correction and then identify the changes needed for multiplicative scaling.
\subsection{Additive Low-Rank Correction}
\label{subsec:additive-low-rank}

Recall that the class
$\mathcal C_{r,B}^{\mathrm{add}}$ in
\eqref{eq:additive-low-rank-class} consists of representations
\[
    A=\Delta Q_0+\Lambda,
    \qquad
    \Delta\in\R,\quad
    Q_0\in\mathcal A_B^{n\times p},\quad
    \operatorname{rank}(\Lambda)\leq r.
\]
After applying the spectral projection from
Section~\ref{subsec:calibration-geometry}, these representations
take the form
\[
    T_\ell A
    =
    \Delta T_\ell Q_0+T_\ell\Lambda.
\]
Since $\operatorname{rank}(T_\ell\Lambda)\leq r$, we can
parameterize the projected correction directly as an
$\ell\times p$ matrix of rank at most $r$.
For $r<\min\{\ell,p\}$, define
\begin{equation}
    D_\ell:=\ell p,
    \qquad
    s_\ell:=r(\ell+p-r)+1,
    \qquad
    J_\ell:=\chi_{\ell,p,r}.
    \label{eq:additive-parameter-counts}
\end{equation}
Here, $D_\ell$ is the target dimension.
By Lemma~\ref{lem:low-rank-parameterizations}, the projected
correction is described by at most $J_\ell$ polynomial maps,
each using $r(\ell+p-r)$ parameters.
The additional parameter in $s_\ell$ accounts for the
global scale $\Delta$.

\begin{theorem}[Additive low-rank correction]
\label{thm:additive-low-rank-weighted}
Let $X\in\R^{M\times n}$ have rank $\rho\geq 1$,
and let $B\geq 1$ and $r\geq 0$ be integers.
For every integer $1\leq\ell\leq\rho$ satisfying
\[
    r<\min\{\ell,p\},
    \qquad
    (\ell-r)(p-r)>1,
\]
we have
\begin{equation}
    \epsilon_X^*(\mathcal C_{r,B}^{\mathrm{add}})
    \geq
    C(D_\ell,s_\ell,J_\ell)
    \max\left\{
        \sigma_\ell(X),\,
        g_{X,\ell}
        \left(\frac{g_{X,\ell}}{a_{X,\ell}}\right)^{
            s_\ell/(D_\ell-s_\ell)}
    \right\}
    L^{-np/(D_\ell-s_\ell)}.
    \label{eq:additive-low-rank-lower-bound}
\end{equation}
Here, $D_\ell,s_\ell,J_\ell$ are given by
\eqref{eq:additive-parameter-counts},
$g_{X,\ell}$ and $a_{X,\ell}$ are defined in
\eqref{eq:calibration-spectral-means}, and
$C$ is the explicit constant in
Proposition~\ref{prop:common-volume-comparison}.
\end{theorem}




\begin{proof}
Fix an admissible $\ell$.
By Lemma~\ref{lem:low-rank-parameterizations}, the set of
$\ell\times p$ matrices of rank at most $r$ is a union
of at most $J_\ell$ images of polynomial maps
\[
    \Psi_j:
    \R^{s_\ell-1}
    \longrightarrow
    \R^{\ell\times p},
\]
each of degree at most two.
For $r=0$, a single constant map with value zero suffices.
For every $Q_0\in\mathcal A_B^{n\times p}$ and every
index $j$, define
\[
    \Phi_{Q_0,j}(\Delta,z)
    :=
    \Delta T_\ell Q_0+\Psi_j(z),
    \qquad
    (\Delta,z)\in\R\times\R^{s_\ell-1}.
\]
After identifying $\R^{\ell\times p}$ with
$\R^{D_\ell}$, this is a polynomial map
$\R^{s_\ell}\to\R^{D_\ell}$ of degree at most two.

If $A=\Delta Q_0+\Lambda$ belongs to
$\mathcal C_{r,B}^{\mathrm{add}}$, then
$\operatorname{rank}(T_\ell\Lambda)\leq r$.
Hence $T_\ell\Lambda=\Psi_j(z)$ for some $j$ and $z$,
which gives
\[
    T_\ell A=\Phi_{Q_0,j}(\Delta,z).
\]
Consequently,
\[
    \mathcal V_\ell(\mathcal C_{r,B}^{\mathrm{add}})
    \subseteq
    \bigcup_{Q_0\in\mathcal A_B^{n\times p}}
    \bigcup_j
    \operatorname{Im}(\Phi_{Q_0,j}).
\]
The union contains at most $J_\ell L^{np}$ polynomial
images, each parameterized by $s_\ell$ real variables.

The assumptions imply
\[
    D_\ell-s_\ell
    =
    (\ell-r)(p-r)-1>0,
\]
and $s_\ell\geq 1$.
We can then apply
Proposition~\ref{prop:common-volume-comparison} to
$E_\ell$ and
$\mathcal V_\ell(\mathcal C_{r,B}^{\mathrm{add}})$.
The semiaxes of $E_\ell$ are
$\sigma_1(X),\ldots,\sigma_\ell(X)$, each repeated $p$
times, so the quantities $\mu_D$, $g$, and $a$ in that
proposition equal
$\sigma_\ell(X)$, $g_{X,\ell}$, and $a_{X,\ell}$,
respectively.
Combining the resulting bound with
\[
    \epsilon_X^*(\mathcal C_{r,B}^{\mathrm{add}})
    \geq
    \sup_{Y\in E_\ell}
    \operatorname{dist}\!\left(
        Y,\mathcal V_\ell(\mathcal C_{r,B}^{\mathrm{add}})
    \right),
\]
which follows from \eqref{eq:spectral-reduction},
proves \eqref{eq:additive-low-rank-lower-bound}.
\end{proof}

\begin{remark}[Exact representation when $\ell=p=r+1$]
Here, we give a brief explanation for the condition $(\ell-r)(p-r)>1$. Indeed, if $r<\min\{\ell,p\}$, the equality $(\ell-r)(p-r)=1$
occurs precisely when $\ell=p=r+1$. In this case $D_\ell=s_\ell$,
and every $Z\in\R^{p\times p}$ can be written as $T_\ell A$
for some $A\in\mathcal C_{r,B}^{\mathrm{add}}$.

If $Z$ is invertible, choose a coordinate vector
$e_i\in\R^n$ with $T_\ell e_i\ne 0$ and set
$ v=Z^{-1}T_\ell e_i$. Choose $j$ with $v_j\ne 0$
and let $ e_j$ be the $j$th coordinate vector in $\R^p$.
With $Q_0= e_i e_j^\top\in\mathcal A_B^{n\times p}$
and $\Delta=1/v_j$, the matrix $H=Z-\Delta T_\ell Q_0$
satisfies $H v=0$, so $\operatorname{rank}(H)\leq p-1=r$.
If $Z$ is singular, take $Q_0=0$, $\Delta=0$, and $H=Z$.
In either case, the correction $\Lambda=V_\ell\Sigma_\ell^{-1}H$
has rank at most $r$ and satisfies $T_\ell\Lambda=H$.
Thus $A=\Delta Q_0+\Lambda$ belongs to
$\mathcal C_{r,B}^{\mathrm{add}}$ and satisfies $T_\ell A=Z$.

When $\ell=\rho$, we have $X=U_\ell T_\ell$. For each $W$,
taking $Z=T_\ell W$ therefore gives an $A$ with $XA=XW$, so
$\epsilon_X^*(\mathcal C_{r,B}^{\mathrm{add}})=0$.
\end{remark}
\subsection{Multiplicative Low-Rank Scaling}
\label{subsec:multiplicative-scaling}

We next consider the class $\mathcal M_{t,B}$ defined in
\eqref{eq:multiplicative-scaling-class}, whose elements
have the form
\[
    A=Q_0\odot Z,
    \qquad
    Q_0\in\mathcal A_B^{n\times p},
    \qquad
    \operatorname{rank}(Z)\leq t.
\]
When $t=0$, this class contains only the zero matrix, and
\[
    \epsilon_X^*(\mathcal M_{0,B})
    =
    \sup_{\norm{W}_F\leq 1}\norm{XW}_F
    =
    \sigma_1(X).
\]
We consider $1\leq t<\min\{n,p\}$ below.

By Lemma~\ref{lem:low-rank-parameterizations}, the scaling
matrices can be described by at most $\chi_{n,p,t}$
polynomial maps, each using $t(n+p-t)$ parameters.
Accordingly, set
\begin{equation}
    s_t:=t(n+p-t),
    \qquad
    J_t:=\chi_{n,p,t},
    \qquad
    D_\ell:=\ell p.
    \label{eq:multiplicative-parameter-counts}
\end{equation}
The projected representations take the form
$T_\ell(Q_0\odot Z)$.
Because projection does not generally commute with
entrywise multiplication, we parameterize $Z$ before
applying $T_\ell$.
Thus, the parameter count $s_t$ retains the original
dimension $n$ and is independent of $\ell$.

\begin{theorem}[Rank-constrained multiplicative scaling]
\label{thm:LR-weighted}
Let $X\in\R^{M\times n}$ have rank $\rho\geq 1$,
and let $B\geq 1$ and $1\leq t<\min\{n,p\}$ be integers.
For every integer $1\leq\ell\leq\rho$ satisfying
\[
    D_\ell>s_t,
    \qquad\text{equivalently}\qquad
    \ell p>t(n+p-t),
\]
we have
\begin{equation}
    \epsilon_X^*(\mathcal M_{t,B})
    \geq
    C(D_\ell,s_t,J_t)
    \max\left\{
        \sigma_\ell(X),\,
        g_{X,\ell}
        \left(\frac{g_{X,\ell}}{a_{X,\ell}}\right)^{
            s_t/(D_\ell-s_t)}
    \right\}
    L^{-np/(D_\ell-s_t)}.
    \label{eq:multiplicative-scaling-lower-bound}
\end{equation}
Here, $D_\ell,s_t,J_t$ are given by
\eqref{eq:multiplicative-parameter-counts},
$g_{X,\ell}$ and $a_{X,\ell}$ are defined in
\eqref{eq:calibration-spectral-means}, and
$C$ is the explicit constant in
Proposition~\ref{prop:common-volume-comparison}.
\end{theorem}


\begin{proof}
Fix an admissible $\ell$.
By Lemma~\ref{lem:low-rank-parameterizations}, the set
of $n\times p$ matrices of rank at most $t$ is covered
by the images of at most $J_t$ polynomial maps
\[
    \Theta_j:\R^{s_t}\longrightarrow\R^{n\times p},
\]
each of degree at most two.
For every $Q_0\in\mathcal A_B^{n\times p}$, define
\[
    \Phi_{Q_0,j}(z)
    :=
    T_\ell\bigl(Q_0\odot\Theta_j(z)\bigr).
\]
Since $Z\mapsto T_\ell(Q_0\odot Z)$ is linear for
fixed $Q_0$, each $\Phi_{Q_0,j}$ has degree at most
two and uses $s_t$ parameters.
Their images cover
$\mathcal V_\ell(\mathcal M_{t,B})$, with at most
$J_tL^{np}$ images in total.

The assumptions give $1\leq s_t<D_\ell$.
Applying
Proposition~\ref{prop:common-volume-comparison}
to $E_\ell$ and
$\mathcal V_\ell(\mathcal M_{t,B})$,
and then using \eqref{eq:spectral-reduction},
proves \eqref{eq:multiplicative-scaling-lower-bound}.
\end{proof}

\begin{remark}[Row and column scales]
The case $t=1$ corresponds to separate row and column scales \cite{xu2024onebit, ordentlich2026high, lifar2026watersic}.
Writing $Z=uv^\top$ with $u\in\R^n$ and $v\in\R^p$ gives
\[
    Q_0\odot Z
    = \operatorname{diag}(u)Q_0\operatorname{diag}(v).
\]
\end{remark}

\section{Group Scaling with Additive Low-Rank Correction}
\label{sec:group-additive}

{Our methods can also be used to derive lower bounds for representations that combine
group scaling (this section) or rank-constrained multiplicative scaling (Appendix \ref{sec:multiplicative-additive})}
with an additive low-rank correction.
For each fixed finite-alphabet matrix, we construct polynomial
maps for the projected representations by adding the maps
for the scaling and correction components.
Their degree remains at most two, while their parameter
counts add.
Proposition~\ref{prop:common-volume-comparison} thus
applies to both combined classes, accounting for the
flexibility of choosing the two components jointly.

For $1\leq\ell\leq\rho$ and
$0\leq r<\min\{\ell,p\}$, we write
\[
    D_\ell:=\ell p,
    \qquad
    h_\ell:=r(\ell+p-r).
\]
Here, as usual, $D_\ell$ is the projected target dimension, and
$h_\ell$ is the number of parameters used to describe
the projected additive correction.

Recall that the class
$\mathcal C_{r,k,B}^{\mathrm{grp+add}}$ in
\eqref{eq:composite-group-class} consists of representations
\[
    A=Q_0\odot(S\otimes\mathbf1_k)+\Lambda,
    \qquad
    \operatorname{rank}(\Lambda)\leq r,
\]
where $Q_0\in\mathcal A_B^{n\times p}$,
$S\in\R^{m\times p}$, and $m=n/k$.
For fixed $Q_0$, the group scales enter linearly and
contribute $mp$ parameters.
Together with the $h_\ell$ parameters for the projected
additive correction, this gives
\begin{equation}
    s_\ell^{\mathrm{grp}}:=mp+h_\ell,
    \qquad
    J_\ell^{\mathrm{grp}}:=\chi_{\ell,p,r}.
    \label{eq:group-additive-parameter-counts}
\end{equation}
The number $J_\ell^{\mathrm{grp}}$ comes from the
low-rank parameterizations, since the group-scaling
component requires only one linear map for each $Q_0$.

\begin{theorem}[Group scaling with additive low-rank correction]
\label{thm:group-additive}
Let $X\in\R^{M\times n}$ have rank $\rho\geq 1$.
Let $B\geq 1$, $r\geq 0$, and $k\geq 2$ be integers
with $k\mid n$, and set $m:=n/k$.
For every integer $1\leq\ell\leq\rho$ satisfying
\[
    r<\min\{\ell,p\},
    \qquad
    (\ell-r)(p-r)>mp,
\]
we have
\begin{equation}
\begin{split}
    \epsilon_X^*(\mathcal C_{r,k,B}^{\mathrm{grp+add}})
    \geq{}&
    C\!\left(
        D_\ell,s_\ell^{\mathrm{grp}},
        J_\ell^{\mathrm{grp}}
    \right)
    L^{-np/(D_\ell-s_\ell^{\mathrm{grp}})}\cdot
    \max\left\{
        \sigma_\ell(X),\,
        g_{X,\ell}
        \left(\frac{g_{X,\ell}}{a_{X,\ell}}\right)^{
            s_\ell^{\mathrm{grp}}/
            (D_\ell-s_\ell^{\mathrm{grp}})}
    \right\}.
\end{split}
\label{eq:composite-group-joint-lb}
\end{equation}
Here, $s_\ell^{\mathrm{grp}}$ and
$J_\ell^{\mathrm{grp}}$ are given by
\eqref{eq:group-additive-parameter-counts},
the spectral means are defined in
\eqref{eq:calibration-spectral-means}, and
$C$ is the explicit constant in
Proposition~\ref{prop:common-volume-comparison}.
\end{theorem}




\begin{proof}
Fix an admissible $\ell$.
By Lemma~\ref{lem:low-rank-parameterizations}, the set
of $\ell\times p$ matrices of rank at most $r$ is a
union of at most $J_\ell^{\mathrm{grp}}$ images of
polynomial maps
\[
    \Psi_j:\R^{h_\ell}\longrightarrow\R^{\ell\times p},
\]
each of degree at most two.
For $r=0$, a single constant map with value zero
suffices.

For every $Q_0\in\mathcal A_B^{n\times p}$ and every
index $j$, define
\[
    \Phi_{Q_0,j}(S,z)
    :=
    T_\ell\!\left(
        Q_0\odot(S\otimes\mathbf1_k)
    \right)+\Psi_j(z),
    \qquad
    (S,z)\in\R^{m\times p}\times\R^{h_\ell}.
\]
The first term is linear in $S$, and the second has
degree at most two in $z$.
After identifying the domain with
$\R^{s_\ell^{\mathrm{grp}}}$ and the codomain with
$\R^{D_\ell}$, each $\Phi_{Q_0,j}$ is a
polynomial map of degree at most two.

For any
$A=Q_0\odot(S\otimes\mathbf1_k)+\Lambda$
in $\mathcal C_{r,k,B}^{\mathrm{grp+add}}$, we have
$\operatorname{rank}(T_\ell\Lambda)\leq r$.
Hence $T_\ell\Lambda=\Psi_j(z)$ for some $j$ and $z$,
so that
\[
    T_\ell A=\Phi_{Q_0,j}(S,z).
\]
Consequently,
\[
    \mathcal V_\ell
    \bigl(\mathcal C_{r,k,B}^{\mathrm{grp+add}}\bigr)
    \subseteq
    \bigcup_{Q_0\in\mathcal A_B^{n\times p}}
    \bigcup_j
    \operatorname{Im}(\Phi_{Q_0,j}).
\]
This union contains at most
$J_\ell^{\mathrm{grp}}L^{np}$ polynomial images,
each using $s_\ell^{\mathrm{grp}}$ parameters.

Since $mp\geq 1$ and $h_\ell\geq 0$, we have
$s_\ell^{\mathrm{grp}}\geq 1$.
Moreover, the assumptions give
\[
    D_\ell-s_\ell^{\mathrm{grp}}
    =
    (\ell-r)(p-r)-mp>0.
\]
Proposition~\ref{prop:common-volume-comparison}
thus applies to $E_\ell$ and the projected
representation class.
The smallest semiaxis of $E_\ell$ is
$\sigma_\ell(X)$, and its spectral means are
$g_{X,\ell}$ and $a_{X,\ell}$.
Combining the resulting bound with
\eqref{eq:spectral-reduction} proves
\eqref{eq:composite-group-joint-lb}.
\end{proof}





\section*{AI Usage Statement}
During the preparation of this manuscript, the authors used ChatGPT (OpenAI) to assist in refining arguments, checking mathematical correctness, and polishing the paper. The authors reviewed and verified the resulting content and assume full responsibility for the manuscript, including the accuracy of all mathematical statements and proofs.

\section*{Acknowledgments}
We gratefully acknowledge partial support from the National Science Foundation through grant DMS-2410717.  RS thanks OpenAI for complimentary
access to ChatGPT for Academic Researchers. 

\bibliographystyle{plainnat}
\bibliography{references}
\appendix

\section{Multiplicative Low-Rank Scaling}\label{app:mul lora derive}

In this section, we briefly discuss the motivation behind defining the multiplicative low-rank scaling class \eqref{eq:multiplicative-scaling-class}. To approach extreme 1-bit groupwise quantization, a small group size \cite{frantar2022gptq, dettmers2023spqr} is often used for more flexible scaling and better quantization result at the expense of a higher effective bit-width per weight. For example, a 16-bit floating point scale for each group of size 32 effectively adds 0.5-bit per weight. OneBit \cite{xu2024onebit} addresses this trade-off by assigning  a scale to each input and output channel, allowing the scale to  vary across individual weights while still using a similar number of scaling parameters.  This corresponds to the identity below:
\[
    \operatorname{diag}(u)Q_0\operatorname{diag}(v)
    = Q_0\odot(uv^\top).
\]
LoRDS \cite{tang2026breaking} further generalizes OneBit by replacing the rank-1 $uv^\top$ by a low-rank matrix $UV^\top$, which corresponds to the representation class \eqref{eq:multiplicative-scaling-class}.

To effectively go below 1-bit quantization, NANOQUANT \cite{chong2026nanoquant} replaces $Q_0$ by a low-rank matrix $Q_0^l (Q_0^r)^\top$ where $Q_0^l, Q_0^r$ are both 1-bit  matrices. Double binary factorization (DBF) \cite{bovza2025addition} and LittleBit \cite{lee2026littlebit} adopt a similar approach with an additional scaling in the middle
\[
    \operatorname{diag}(u)Q_0^l \operatorname{diag}(s)
    (Q_0^r)^\top\operatorname{diag}(v),
\]
which can be rewritten as
\[
    \left[Q_0^l \odot (us^\top)\right]
    \left[Q_0^r \odot (v\mathbf 1_d^\top)\right]^\top,
\]
where $d$ is the shared latent width of $Q_0^l$ and $Q_0^r$.
Multi-Envelope DBF (MDBF) \cite{ichikawa2025more} extends this to a more general
\[
\left[Q_0^l \odot(U_1V_1^\top)\right] \left[Q_0^r \odot(U_2V_2^\top)\right]^\top,
\]
which replaces the rank-1 scaling with a general low-rank scaling just as LoRDS generalizes OneBit. This can be viewed as a product of two elements in our multiplicative low-rank scaling class.

\section{Estimate of the Group-Scaling Constant}
\label{app:group-scaling-constant}

Let $d:=\rho-m$. Under the identification
$\R^\rho=\R^m\times\R^d$, we have
\[
    \left(\sqrt{\frac{m}{\rho}}\,B_2^m\right)
    \times
    \left(\sqrt{\frac{d}{\rho}}\,B_2^d\right)
    \subseteq B_2^\rho,
\]
where $B_2^j$ denotes the Euclidean unit ball in $\R^j$.
Comparing volumes gives
\[
    C_{\rho,m}^{\,d}
    =
    \frac{v_\rho}{v_m v_d}
    \geq
    \left(\frac{m}{\rho}\right)^{m/2}
    \left(\frac{d}{\rho}\right)^{d/2}.
\]
Moreover, $\log(1+u)\leq u$ for $u\geq 0$ implies
\[
    \left(\frac{m}{\rho}\right)^{m/2}
    =
    \exp\left(
        -\frac{m}{2}\log\left(1+\frac{d}{m}\right)
    \right)
    \geq e^{-d/2}.
\]
Combining these inequalities yields
\[
    C_{\rho,m}^{\,d}
    \geq
    \left(\frac{d}{e\rho}\right)^{d/2},
    \qquad\text{and hence}\qquad
    C_{\rho,m}
    \geq
    \sqrt{\frac{\rho-m}{e\rho}}.
\]
\section{Proof of Lemma~\ref{lem:cube-radius}}
\label{app:cube-radius}

\begin{proof}
Write $E=A^{1/2}B_2^D$, where $A\in\R^{D\times D}$
is symmetric positive definite with eigenvalues
$\mu_1^2,\ldots,\mu_D^2$. Then
\[
    \frac{\operatorname{tr}(A)}{D}
    =
    \frac1D\sum_{i=1}^{D}\mu_i^2
    =
    a^2.
\]
By the Schur--Horn theorem~\cite{Horn_Johnson_2012},
there exists an orthogonal matrix $R$ such that all
diagonal entries of $RAR^\top$ equal this average:
\[
    e_j^\top RAR^\top e_j=a^2,
    \qquad j=1,\ldots,D,
\]
where $e_j$ denotes the $j$th standard basis vector.
For every $x\in B_2^D$, the Cauchy--Schwarz inequality gives
\[
    \left|e_j^\top RA^{1/2}x\right|
    \leq
    \left(e_j^\top RAR^\top e_j\right)^{1/2}
    \norm{x}_2
    \leq a.
\]
Thus, every coordinate of every point in $RE$ has
magnitude at most $a$, proving
\[
    RE\subseteq a[-1,1]^D.
\]
To prove optimality, let $\widetilde R\in\R^{D\times D}$
be any orthogonal matrix. Since $E=A^{1/2}B_2^D$, we have
\begin{align*}
    \left(
        \sup_{z\in E}\norm{\widetilde Rz}_\infty
    \right)^2=
    \max_{1\leq j\leq D}
    e_j^\top\widetilde R A\widetilde R^\top e_j\geq
    \frac{\operatorname{tr}
    (\widetilde R A\widetilde R^\top)}{D}
    =
    \frac{\operatorname{tr}(A)}{D}
    =
    a^2.
\end{align*}
Therefore, every orthogonal image of $E$ requires a
centered cube of radius at least $a$, which proves
optimality.
\end{proof}
\section{Proof of Corollary~\ref{cor:zk-polynomial-image}}
\label{app:polynomial-covering}

We first recall the notion of a regular set from
\cite[Definition~2.1]{zhang2025covering}
and the covering theorem used in the proof.
\begin{definition}[$(\kappa,s)$-regular set]
Let $\kappa\geq 1$ and $1\leq s\leq D$.
A set $S\subseteq\R^D$ is called $(\kappa,s)$-regular if
the following conditions hold:
\begin{enumerate}
    \item For each integer $0\leq h\leq s$, the intersection
    $S\cap\mathcal L$ has at most $\kappa$ path connected
    components for almost every affine subspace
    $\mathcal L\subseteq\R^D$ of codimension $h$.
    \item For each integer $s<h\leq D$, the intersection
    $S\cap\mathcal L$ is empty for almost every affine
    subspace $\mathcal L\subseteq\R^D$ of codimension $h$.
\end{enumerate}
Here, almost every refers to the Euclidean-motion-invariant
measure on the corresponding affine Grassmannian.
\end{definition}

The following is the form of
\cite[Theorem~2.6]{zhang2025covering} needed here.

\begin{theorem}[Zhang--Kileel covering bound]
\label{thm:zk-regular}
Let $S\subseteq R[-1,1]^D$ be $(\kappa,s)$-regular,
where $R>0$ and $1\leq s\leq D$.
Then, for every $0<\eta\leq\operatorname{diam}(S)$,
\[
    \mathcal N(S,\eta)
    \leq
    2\kappa
    \left(
        \frac{2RsD^{3/2}}{\eta}
    \right)^s.
\]
\end{theorem}

The covering number in \cite{zhang2025covering} requires centers
to belong to $S$. Its upper bound therefore also applies
under our convention, which allows centers in the ambient
space.

\begin{proof}[Proof of Corollary~\ref{cor:zk-polynomial-image}]
Fix $R>0$ and set
\[
    V_R
    :=
    \operatorname{Im}(\Phi)\cap R[-1,1]^D.
\]
If $V_R$ is empty, the conclusion is immediate.
Thus assume that $V_R$ is nonempty.

We first verify that $V_R$ is $(\kappa,s)$-regular with $\kappa:=4\cdot7^{s+D-1}.$ Fix an affine subspace $\mathcal L\subseteq\R^D$ of
codimension $h\leq s$, represented by independent affine
equations
\[
    f_i(y)=0,
    \qquad i=1,\ldots,h.
\]
Introduce slack variables $\omega\in\R^D$ and define
\[
\begin{split}
    \mathcal Z_{\mathcal L}
    :=\{(x,\omega)\in\R^s\times\R^D:\;&
    f_i(\Phi(x))=0,\quad i=1,\ldots,h,\\
    &\Phi_j(x)^2+\omega_j^2=R^2,
    \quad j=1,\ldots,D\}.
\end{split}
\]
Every defining equation has degree at most four in
$s+D$ variables.
The Petrovskii--Oleinik--Milnor--Thom bound
(see~\cite[Theorem~2]{milnor1964betti} and
\cite[Proposition~2.14]{zhang2025covering})
thus implies that $\mathcal Z_{\mathcal L}$
has at most
\[
    4(2\cdot4-1)^{s+D-1}
    =
    4\cdot 7^{s+D-1}
    =
    \kappa
\]
path connected components.

The continuous map $(x,\omega)\mapsto\Phi(x)$
maps $\mathcal Z_{\mathcal L}$ onto $V_R\cap\mathcal L$.
Indeed, the slack equations are solvable in real
$\omega_j$ precisely when $|\Phi_j(x)|\leq R$.
Since the continuous image of a path connected set is path
connected, $V_R\cap\mathcal L$ has at most $\kappa$
path connected components.

Moreover, $V_R$ is semialgebraic of dimension at most $s$.
For a fixed normal subspace of dimension $h>s$, its
orthogonal projection onto that subspace also has dimension
at most $s$, and hence has zero $h$-dimensional Lebesgue
measure. Thus, almost every translate of an affine subspace
of codimension $h>s$ is disjoint from $V_R$.
This verifies the second regularity condition.

For $0<\eta\leq\operatorname{diam}(V_R)$,
Theorem~\ref{thm:zk-regular} now gives
\begin{align*}
    \mathcal N(V_R,\eta)
    &\leq
    8\cdot 7^{s+D-1}
    \left(
        \frac{2RsD^{3/2}}{\eta}
    \right)^s=
    K_{D,s}\left(\frac{R}{\eta}\right)^s,
\end{align*}
where
\[
    K_{D,s}
    =
    8\cdot 7^{s+D-1}
    \left(2sD^{3/2}\right)^s.
\]

Finally, if
$\operatorname{diam}(V_R)<\eta\leq 2R$,
one ball centered at any point of $V_R$ covers $V_R$.
The same bound remains valid because
\[
    K_{D,s}\left(\frac{R}{\eta}\right)^s
    \geq
    \frac{K_{D,s}}{2^s}
    =
    8\cdot 7^{s+D-1}
    \left(sD^{3/2}\right)^s
    \geq 1.
\]
This proves the result for every $0<\eta\leq 2R$.
\end{proof}
\section{Proof of Lemma~\ref{lem:low-rank-parameterizations}}
\label{app:low-rank-parameterizations}

\begin{proof}
When $r=0$, the set $\mathcal R_0^{u,v}$ consists only
of the zero matrix. It is thus the image of a single
constant map.

Suppose $r\geq 1$.
For each subset $I\subseteq\{1,\ldots,u\}$ of cardinality
$r$, choose a fixed permutation matrix $P_I$ that moves
the rows indexed by $I$ to the first $r$ positions.
Define
\[
    \Psi_I(R_0,Y)
    :=
    P_I^\top
    \begin{pmatrix}
        R_0\\
        YR_0
    \end{pmatrix},
    \qquad
    R_0\in\R^{r\times v},
    \quad
    Y\in\R^{(u-r)\times r}.
\]
After identifying its domain with a Euclidean space,
$\Psi_I$ is a polynomial map with
\[
    rv+(u-r)r=r(u+v-r)
\]
variables and coordinate functions of degree at most two.
Every matrix in its image has rank at most $r$, since
\[
    \Psi_I(R_0,Y)
    =
    P_I^\top
    \begin{pmatrix}
        I_r\\
        Y
    \end{pmatrix}
    R_0.
\]

Conversely, let $Z\in\R^{u\times v}$ have rank $q\leq r$.
Choose $q$ rows forming a basis of its row space and,
if $q<r$, add distinct row indices until the resulting
set $I$ has cardinality $r$.
The first $r$ rows of $P_I Z$ then form a matrix $R_0$
whose rows span the row space of $Z$.
Every remaining row is a linear combination of the rows
of $R_0$, so there exists $Y\in\R^{(u-r)\times r}$ such that
\[
    P_I Z
    =
    \begin{pmatrix}
        R_0\\
        YR_0
    \end{pmatrix}.
\]
Hence $Z=\Psi_I(R_0,Y)$, and therefore
\[
    \mathcal R_r^{u,v}
    =
    \bigcup_{\substack{I\subseteq\{1,\ldots,u\}\\|I|=r}}
    \operatorname{Im}(\Psi_I).
\]
This construction uses $\binom{u}{r}$ polynomial maps.

Applying the same construction to $Z^\top$ and transposing
the outputs gives a second collection of $\binom{v}{r}$
polynomial maps, each with the same parameter count and
degree bound.
Choosing the smaller collection proves the claimed count
\[
    \chi_{u,v,r}
    =
    \min\left\{
        \binom{u}{r},\binom{v}{r}
    \right\}.
\]
\end{proof}

\section{Multiplicative Low-Rank Scaling Combined with Additive Low-Rank Correction}
\label{sec:multiplicative-additive}

We now consider the class
$\mathcal C_{r,t,B}^{\mathrm{mult+add}}$ defined by
\begin{equation}
    \mathcal C_{r,t,B}^{\mathrm{mult+add}}
    :=
    \left\{
        A+\Lambda:
        A\in\mathcal M_{t,B},\
        \Lambda\in\R^{n\times p},\
        \operatorname{rank}(\Lambda)\le r
    \right\}.
    \label{eq:composite-mult-class}
\end{equation} 
An element in this class has the form
\[
    A=Q_0\odot Z+\Lambda,
    \qquad
    Q_0\in\mathcal A_B^{n\times p},
    \qquad
    \operatorname{rank}(Z)\leq t,
    \qquad
    \operatorname{rank}(\Lambda)\leq r.
\]
As in Section~\ref{subsec:multiplicative-scaling}, we
parameterize $Z$ in its original $n\times p$ dimensions
before applying the calibration projection.
The additive term satisfies
$\operatorname{rank}(T_\ell\Lambda)\leq r$, so its
projected values can be parameterized directly in
$\R^{\ell\times p}$.
Using $s_t=t(n+p-t)$ and $h_\ell=r(\ell+p-r)$, set
\begin{equation}
\begin{split}
    s_\ell^{\mathrm{mult}}
    &:=s_t+h_\ell
    =t(n+p-t)+r(\ell+p-r),\\
    J_\ell^{\mathrm{mult}}
    &:=\chi_{n,p,t}\chi_{\ell,p,r}.
\end{split}
\label{eq:multiplicative-additive-parameter-counts}
\end{equation}
The parameter counts add because the two components
are chosen independently.
Each parameterization of the scaling matrix can be
paired with each parameterization of the projected
correction, giving the product in
$J_\ell^{\mathrm{mult}}$.

\begin{theorem}[Multiplicative scaling with additive low-rank correction]
\label{thm:multiplicative-additive}
Let $X\in\R^{M\times n}$ have rank $\rho\geq 1$.
Let $B\geq 1$ and $r\geq 0$ be integers, and let $t$
be an integer satisfying $1\leq t<\min\{n,p\}$.
For every integer $1\leq\ell\leq\rho$ satisfying
\[
    r<\min\{\ell,p\},
    \qquad
    t(n+p-t)+r(\ell+p-r)<\ell p,
\]
we have
\begin{equation}
\begin{split}
    \epsilon_X^*(\mathcal C_{r,t,B}^{\mathrm{mult+add}})
    \geq{}&
    C\!\left(
        D_\ell,s_\ell^{\mathrm{mult}},
        J_\ell^{\mathrm{mult}}
    \right)
    L^{-np/(D_\ell-s_\ell^{\mathrm{mult}})}\cdot
    \max\left\{
        \sigma_\ell(X),\,
        g_{X,\ell}
        \left(\frac{g_{X,\ell}}{a_{X,\ell}}\right)^{
            s_\ell^{\mathrm{mult}}/
            (D_\ell-s_\ell^{\mathrm{mult}})}
    \right\}.
\end{split}
\label{eq:composite-mult-lb}
\end{equation}
Here, $s_\ell^{\mathrm{mult}}$ and
$J_\ell^{\mathrm{mult}}$ are given by
\eqref{eq:multiplicative-additive-parameter-counts},
the spectral means are defined in
\eqref{eq:calibration-spectral-means}, and
$C$ is the explicit constant in
Proposition~\ref{prop:common-volume-comparison}.
\end{theorem}

\begin{proof}
Fix an admissible $\ell$.
By Lemma~\ref{lem:low-rank-parameterizations}, the
$n\times p$ matrices of rank at most $t$ are covered
by the images of at most $\chi_{n,p,t}$ polynomial maps
\[
    \Theta_i:
    \R^{s_t}\longrightarrow\R^{n\times p},
\]
and the $\ell\times p$ matrices of rank at most $r$
are covered by the images of at most
$\chi_{\ell,p,r}$ polynomial maps
\[
    \Psi_j:
    \R^{h_\ell}\longrightarrow\R^{\ell\times p}.
\]
All these maps have degree at most two.
When $r=0$, we use the constant zero map on $\R^0$
for the additive term.

For each $Q_0\in\mathcal A_B^{n\times p}$ and each
pair of indices $(i,j)$, define
\[
    \Phi_{Q_0,i,j}(x,z)
    :=
    T_\ell\!\left(Q_0\odot\Theta_i(x)\right)
    +\Psi_j(z),
    \qquad
    (x,z)\in\R^{s_t}\times\R^{h_\ell}.
\]
For fixed $Q_0$, the map
$Z\mapsto T_\ell(Q_0\odot Z)$ is linear.
Adding the two polynomial terms therefore gives a map
of degree at most two.
After identifying the domain and codomain with Euclidean
spaces, $\Phi_{Q_0,i,j}$ maps
$\R^{s_\ell^{\mathrm{mult}}}$ into $\R^{D_\ell}$.

For any $A=Q_0\odot Z+\Lambda$ in
$\mathcal C_{r,t,B}^{\mathrm{mult+add}}$, there exist
$i,x$ such that $Z=\Theta_i(x)$.
Moreover, $\operatorname{rank}(T_\ell\Lambda)\leq r$,
so $T_\ell\Lambda=\Psi_j(z)$ for some $j,z$.
Hence
\[
    T_\ell A=\Phi_{Q_0,i,j}(x,z),
\]
and consequently
\[
    \mathcal V_\ell
    \bigl(\mathcal C_{r,t,B}^{\mathrm{mult+add}}\bigr)
    \subseteq
    \bigcup_{Q_0\in\mathcal A_B^{n\times p}}
    \bigcup_{i,j}
    \operatorname{Im}(\Phi_{Q_0,i,j}).
\]
The union contains at most
$J_\ell^{\mathrm{mult}}L^{np}$ polynomial images,
each using $s_\ell^{\mathrm{mult}}$ variables.

Since $s_t\geq 1$ and $h_\ell\geq 0$, we have
$s_\ell^{\mathrm{mult}}\geq 1$.
The assumed dimension inequality gives
$s_\ell^{\mathrm{mult}}<D_\ell$.
Proposition~\ref{prop:common-volume-comparison}
therefore applies to $E_\ell$ and the projected
representation class.
The smallest semiaxis of $E_\ell$ is
$\sigma_\ell(X)$, and its spectral means are
$g_{X,\ell}$ and $a_{X,\ell}$.
Combining the resulting bound with
\eqref{eq:spectral-reduction} proves
\eqref{eq:composite-mult-lb}.
\end{proof}

\end{document}